\documentclass[letterpaper]{article} 
\usepackage{aaai2027}  
\pdfoutput=1 
\copyrighttext{Extended version of a paper accepted at AAAI-27, including the technical appendix.} 
\usepackage[hyphens]{url}  
\usepackage{graphicx} 
\usepackage{natbib}  
\usepackage{caption} 
\usepackage{algorithm}
\usepackage[noend]{algpseudocode}
\usepackage{booktabs}
\usepackage{amsmath}
\usepackage{amssymb}
\usepackage{amsfonts}
\usepackage{amsthm}
\usepackage{mathtools}
\usepackage{xspace}
\usepackage{siunitx}
\usepackage{tabularx}
\usepackage{makecell}
\usepackage{enumitem}
\usepackage{tcolorbox}
\usepackage{cleveref}
\usepackage{subcaption}

\crefname{section}{Sect.}{Sects.}
\Crefname{section}{Sect.}{Sects.}
\crefname{subsection}{Sect.}{Sects.}
\Crefname{subsection}{Sect.}{Sects.}
\crefname{equation}{Eq.}{Eqs.}
\Crefname{equation}{Eq.}{Eqs.}
\creflabelformat{equation}{#2#1#3}
\crefname{figure}{Fig.}{Figs.}
\Crefname{figure}{Fig.}{Figs.}
\crefname{table}{Table}{Tables}
\Crefname{table}{Table}{Tables}
\crefname{algorithm}{Alg.}{Algs.}
\Crefname{algorithm}{Alg.}{Algs.}
\crefname{definition}{Def.}{Defs.}
\Crefname{definition}{Def.}{Defs.}
\crefname{theorem}{Theorem}{Theorems}
\Crefname{theorem}{Theorem}{Theorems}
\crefname{proposition}{Prop.}{Props.}
\Crefname{proposition}{Prop.}{Props.}
\crefname{appendix}{Appendix}{Appendices}
\Crefname{appendix}{Appendix}{Appendices}

\newtheorem{theorem}{Theorem}
\newtheorem{lemma}[theorem]{Lemma}

\newtheorem{definition}{Definition}

\newcommand{\algname}{\textsc{TreeSweeper}\xspace}
\newcommand{\woodelf}{\textsc{Woodelf}\xspace}
\newcommand{\woodelfpp}{\textsc{Woodelf++}\xspace}
\newcommand{\sckl}{scikit-learn\xspace}
\newcommand{\epfi}{EPFI\xspace}

\newcommand{\evalf}{\mathit{eval}}
\newcommand{\linkfn}{\ell} 

\algnewcommand\algorithmicyield{\textbf{yield}}
\algnewcommand\Yield[1]{\State \algorithmicyield{} #1}

\title{TreeSweeper: Expected Permutation Feature Importance for Decision Tree Ensembles}

\author{
    Ron Wettenstein\textsuperscript{\rm 1},
    Alexander Nadel\textsuperscript{\rm 2},
    Udi Boker\textsuperscript{\rm 1}
}
\affiliations{
    \textsuperscript{\rm 1}Reichman University, Herzliya, Israel\\
    \textsuperscript{\rm 2}Faculty of Data and Decision Sciences, Technion, Haifa, Israel\\
    ron.wettenstein@post.runi.ac.il, alexandernad@technion.ac.il
}

\begin{document}

\maketitle

\begin{abstract}
Permutation feature importance (PFI) is a widely used explainability method for decision tree ensembles. It estimates feature importance by measuring the decrease in predictive performance after randomly permuting a feature. As the process involves random permutations, practitioners often repeat the computation several times and average the results. Ideally, one would instead compute the Expected Permutation Feature Importance (EPFI), the average over all possible permutations. Our \algname algorithm does exactly that efficiently for decision tree ensembles. 

\algname performs a left-to-right sweep over the model: starting with every split on feature $f$ going left and gradually switching them to the right. This sweep computes all possible predictions obtained by changing the value of $f$. For evaluation metrics like accuracy, MSE, and $R^2$, and an ensemble with $T$ trees, $K$ nodes per tree, and depth $D$, \algname computes the EPFI for $n$ rows in $O(nTKD)$ time. 

On large datasets, \algname is more than six orders of magnitude faster than the naive exact approach. More importantly, our exact approach often outperforms the widely used approximation computed by scikit-learn. For example, on the YearMSD dataset ($n=300{,}000$, $F=90$), \algname computes exact EPFI in 45 seconds, whereas scikit-learn requires 7 minutes to estimate it using its default five repetitions. We further apply the same computational ideas to partial dependence plots for decision tree classifiers, achieving speedups of up to two orders of magnitude over scikit-learn.

\end{abstract}

\begin{links}
    \link{Code}{https://github.com/ron-wettenstein/TreeSweeper}
\end{links}

\section{Introduction}
\label{sec:intro}

Decision tree ensembles are among the most widely used models for tabular data~\cite{grinsztajn2022tree}, creating a growing demand for efficient explainability methods~\cite{should_i_trust_you}. This paper accelerates two of the most popular global explanation techniques for these models: permutation feature importance and partial dependence plots~\cite{understandingglobalfeaturecontributions}.

\begin{figure}[t]
\centering
\includegraphics[width=\linewidth]{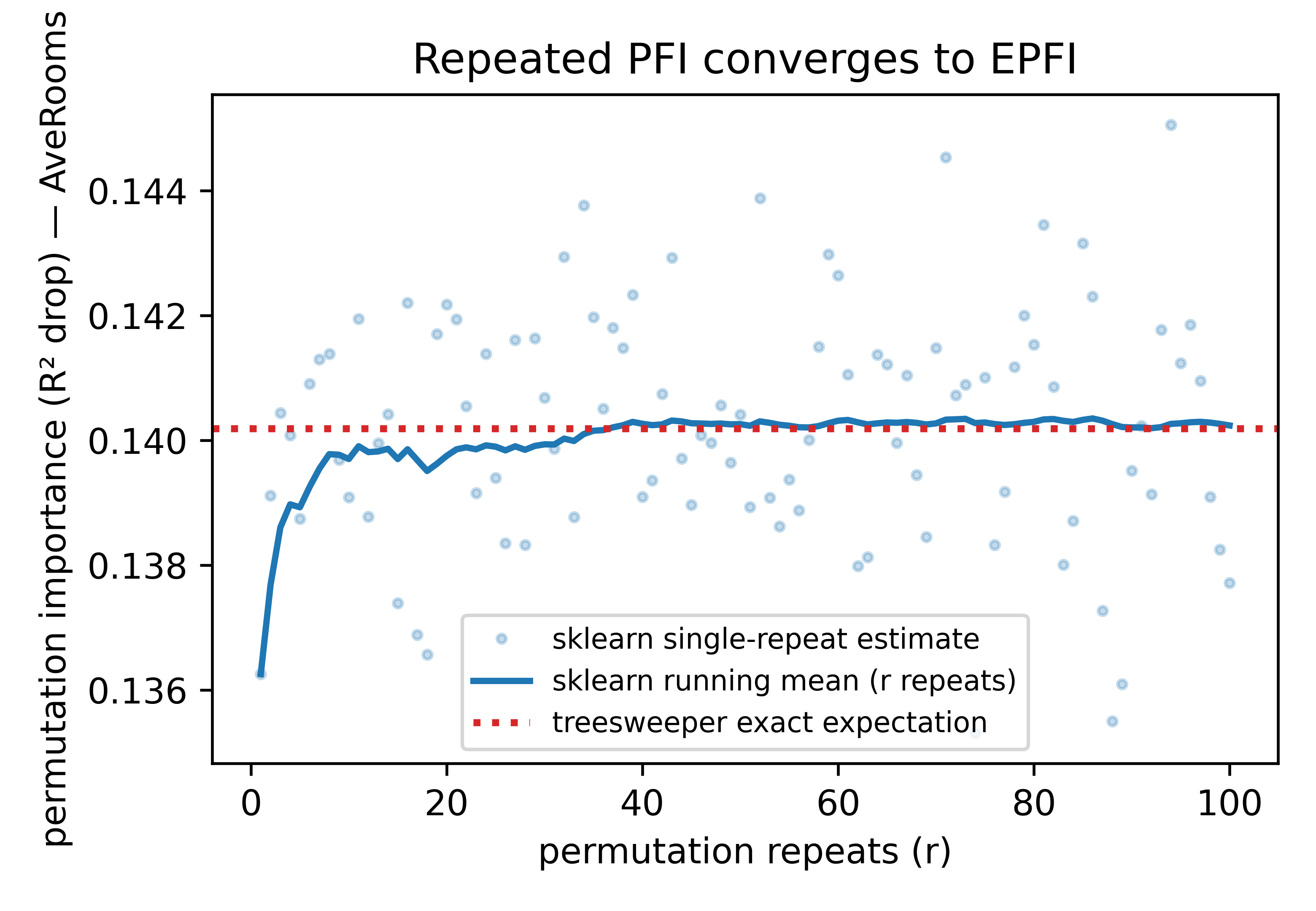}
\caption{Repeated PFI (solid line) slowly converges to the Expected Permutation Feature Importance (EPFI), which \algname computes exactly (horizontal line). Each dot is the $R^2$ drop after one random permutation of \texttt{AveRooms} in California Housing (LightGBM, 100 trees). The solid curve is the running mean over $r=1,\dots,100$ repetitions, and the horizontal line is the EPFI computed by \algname. }
\label{fig:convergence}
\end{figure}

\paragraph{Permutation Feature Importance (PFI)} The intuition behind PFI is simple: to measure how much a model relies on a feature, randomly permute its values across the dataset and observe the drop in performance~\cite{random_forrest}. The larger the drop, the more important the feature. Since a single permutation is noisy, practitioners repeat the procedure $r$ times with different random permutations and average the results. This requires $r$ predictions of the entire dataset for each feature, resulting in $O(rnFTD)$ time (notation in \cref{fig:notations}). More repetitions improve estimation accuracy but increase computation time. Our new approach, \algname, breaks this trade-off for common metrics such as accuracy and $R^2$ by efficiently computing the expected value over infinitely many repetitions.

\paragraph{Partial Dependence Plots (PDP)} A PDP shows how a model’s average prediction changes as a feature varies~\cite{GreedyFunctionApproximation}. For each feature $f$, the PDP evaluates a grid of $G$ values by replacing that feature with each grid value $v$ across all samples and averaging the resulting predictions. 

\paragraph{Full PDPs} A fixed grid may miss narrow effects. For example, a fraud-detection model may assign higher risk to users who leave their annual salary at the default value of \num{60000}. Even a dense grid can miss this spike as it occurs at a single value within a wide range. Tree models change their predictions only at split thresholds. Thus, evaluating the PDP at every threshold in the ensemble captures the full curve, including narrow effects that a fixed grid might miss. \citet{woodelfpp_paper} introduced this approach and called it the \emph{full PDP}.


\paragraph{Fast PDPs for Trees} FastPD~\cite{FastPD} and \woodelfpp~\cite{woodelfpp_paper}, the latter building on the \woodelf~\cite{woodelf_paper, woodelfhd} algorithm, accelerate PDPs for regressors by exploiting the linearity of tree ensembles. This linearity holds when the prediction is a sum of leaf weights, but breaks when this sum is passed through a nonlinear transformation, such as a sigmoid for binary classification or an exponential function for regression with Poisson, Gamma, or Tweedie objectives. These methods therefore do not extend efficiently to PDPs on classifiers or regressors with nonlinear output transformations. Our method, \algname, does not rely on linearity and supports these cases.

\paragraph{Our contributions} All our algorithms build on one tool: a left-to-right sweep over each feature that produces all possible predictions (\cref{fig:sweep}). \Cref{tab:complexity} lists the complexity gains.

\begin{enumerate}
\item We compute the \emph{Expected Permutation Feature Importance} (\epfi), the average PFI over all possible permutations (\cref{fig:convergence}). For every \emph{separable} metric (\cref{def:separable}), such as MSE, accuracy, and $R^2$, \algname computes \epfi exactly in $O(nTKD)$. On MiniBooNE, it takes 18.7 seconds, about $600{,}000\times$ faster than the naive exact approach and $5\times$ faster than \sckl's estimate from five permutations.
\item For non-separable metrics such as Precision and F1, we instead accelerate repeated PFI from $O(rnFTD)$ to $O(nrF + nTKD)$. This acceleration trades $rF$ for the number of nodes $K$ and is especially useful on datasets with many features or in use cases where accuracy is important and many repetitions are needed.
\item We accelerate classifier PDP and full PDP computation. On MiniBooNE, a classifier that \woodelfpp and FastPD do not support, the full PDP takes 19.5 seconds instead of 24.5 minutes with \sckl.
\end{enumerate}

\begin{figure}[t]
    \centering
    \begin{tcolorbox}
        $\boldsymbol{n}$: samples (rows).
        $\boldsymbol{F}$: features.
        $\boldsymbol{T}$: trees. 
        $\boldsymbol{K}$: nodes per tree.
        $\boldsymbol{D}$: tree depth.
        $\boldsymbol{s_f}$: number of distinct split thresholds of feature $f$.
        $\boldsymbol{r}$: number of PFI repetitions.
        $\boldsymbol{\linkfn}$: the link function.
        $\boldsymbol{G}$: number of PDP grid points.
    \end{tcolorbox}
    \caption{Notation used throughout the paper. For simplicity we assume the trees are balanced and the depth is fixed. }
    \label{fig:notations}
\end{figure}

\begin{table}[t]
\centering
\setlength{\tabcolsep}{4pt}
\renewcommand{\arraystretch}{1.25}
\begin{tabular}{l|c|c}
\textbf{Task} & \textbf{SOTA} & \textbf{\algname} \\
\hline 
Exact \epfi & $O(n^2FTD)$ & $O(nTKD)$ \\
$r$ repeats PFI & $O(rnFTD)$ & $O(nrF + nTKD)$ \\
Classifier PDP & $O(nGFTD)$ & $O(GF + nTKD)$ \\
Classifier full PDP & $O(nT^2KD)$ & $O(nTKD)$ \\
\end{tabular}
\caption{Time complexities of the discussed tasks comparing \algname to the state-of-the-art (SOTA). Notation in \cref{fig:notations}. All approaches use $O(n)$ space, except \algname for repeated PFI, which uses $O(nTK)$ space. } 
\label{tab:complexity}
\end{table}

\section{The Tasks at Hand}
\label{sec:tasks}

\begin{table*}[t]
\centering
\setlength{\tabcolsep}{5pt}
\begin{tabular}{l|c|c|c|c|c|c}
 & \textbf{MSE} & \textbf{MAE} & \textbf{LogLoss} & \textbf{Accuracy} & $\boldsymbol{R^2}$ & \textbf{Recall} \\
\hline
$\alpha(y)$ & $0$ & $0$ & $0$ & $0$ & $1$ & $0$ \\
$\beta(y)$ & $1/n$ & $1/n$ & $1/n$ & $1/n$ & $-1/\sum_i (y_i - \bar{y})^2$ & $1/\sum_i [y_i = 1]$ \\
$g(y_i, \hat{y}_i)$ & $(y_i - \hat{y}_i)^2$ & $|y_i - \hat{y}_i|$ & $-y_i \log \hat{y}_i - (1{-}y_i) \log(1{-}\hat{y}_i)$ & $[y_i = \hat{y}_i]$ & $(y_i - \hat{y}_i)^2$ & $[y_i{=}1][\hat{y}_i{=}1]$  \\
\end{tabular}
\caption{Separable formulations of six common evaluation metrics. Writing a metric in the form $\evalf(y, \hat{y}) = \alpha(y) + \beta(y)\sum_{i} g(y_i, \hat{y}_i)$ of \cref{def:separable} proves that it is separable. $[\cdot]$ denotes the indicator function and $\bar{y}$ the label mean. $\hat{y}_i$ is the model's prediction, and for accuracy and Recall the predicted class.}
\label{tab:metrics}
\end{table*}


\subsection{Expected Permutation Feature Importance}
\label{sec:task_PFI}

PFI was introduced by \citet{random_forrest} for Random Forests. It is implemented in \sckl~\cite{scikit-learn}, iml~\cite{molnar2018iml}, DALEX~\cite{DALEX}, and PiML~\cite{sudjianto2023piml}, and it is one of the default global importance tools practitioners reach for.

Formally, let $M$ be a model and let $X$ be the dataset with $n$ rows and $F$ features. Let $y$ be the labels and let $\evalf$ be an evaluation metric. For a permutation $\pi$ of $\{1,\dots,n\}$ and a feature $f$, let $X^{f,\pi}$ denote $X$ with column $f$ permuted by $\pi$, that is, row $i$ receives the $f$ value of row $\pi(i)$. The importance of $f$ under $\pi$ is the change in the evaluation score:
\begin{equation}
\label{eq:PFI}
\mathrm{PFI}_f(\pi) = \evalf\big(y, M(X^{f,\pi})\big) - \evalf\big(y, M(X)\big)
\end{equation}
For greater-is-better metrics the sign is flipped, so that a positive importance always means the feature matters. We write $\sigma$ for this sign, $\sigma=-1$ for greater-is-better metrics and $\sigma=1$ otherwise.

Since $\pi$ is random, $\mathrm{PFI}_f(\pi)$ is a randomized estimator with nonnegligible variance. The standard practice is to repeat the computation $r$ times with fresh permutations and average the results (\sckl exposes this as \texttt{n\_repeats} with the default $\texttt{n\_repeats}=5$). Each repetition re-predicts the whole dataset for every feature, so the approach runs in $O(rnFTD)$ time.


Ideally, one wants the expected permutation feature importance over infinitely many repeats. As the data is finite, there are finitely many permutations and this expectation is well defined: 
\begin{equation}
\label{eq:ePFI}
\mathrm{EPFI}_f = \mathbb{E}_{\pi}\big[\mathrm{PFI}_f(\pi)\big]
\end{equation}
where $\pi$ is drawn uniformly from all $n!$ permutations. \Cref{fig:convergence} shows what \epfi means in practice: the repeated estimates jitter around a fixed value, and \epfi is that value. 

For some metrics, \epfi can be computed exactly in polynomial time. A metric is \emph{decomposable} if it is an average of independent per-row terms~\cite{NIPS2014_3644e33a,NIPS2014_9638ddfc}. For example, MSE and accuracy are decomposable. For a decomposable metric the huge average over the $n!$ permutations collapses: shuffling a column gives each row a $1/n$ chance of ending up with any of the column's $n$ values, so by linearity of expectation, for each row we just try the $n$ values it could receive and average. These results were previously discussed in~\citet{JMLR:v20:18-760}.

The same collapse holds for a slightly broader class of metrics, which we call \emph{separable}.

\begin{definition}[Separable Evaluation Metric]
\label{def:separable}
An evaluation metric $\evalf$ is \emph{separable} if it is an affine function of a sum of per-row terms,
\begin{equation}
\label{eq:separable}
\evalf(y, \hat{y}) = \alpha(y) + \beta(y) \sum_{i=1}^{n} g(y_i, \hat{y}_i),
\end{equation}
where $y$ are the labels, $\hat{y}$ the predictions, $g$ a per-row term, and the coefficients $\alpha$ and $\beta$ depend only on $y$.
\end{definition}

Every decomposable metric is separable with $\alpha(y)\! =\! 0$ and $\beta(y) \!= \!1/n$. \Cref{tab:metrics} writes six common metrics in the form of \cref{eq:separable}, proving that all six are separable. This generalization beyond simple averages also captures metrics that are separable but not decomposable, such as $R^2$ and Recall.

The collapse yields the naive \cref{alg:epfi_naive}: for each feature, set the entire column to each of its $n$ values ($X_{f \gets v}$ denotes $X$ with column $f$ set to $v$), run prediction on the modified data, and average the scores. This requires $n$ full-dataset predictions per feature, resulting in $O(n^2FTD)$ time.

\begin{algorithm}[t]
\caption{Naive exact \epfi for a separable metric}
\label{alg:epfi_naive}
\begin{algorithmic}[1]
\Function{NaiveEPFI}{$M, X, y, \evalf$}
\State $\mathit{base} \gets \evalf(y, \linkfn(M(X)))$
\For{each feature $f$}
    \State $e_f \gets 0$
    \For{$j \gets 1$ \textbf{to} $n$}
        \State $e_f \gets e_f + \evalf\big(y, \linkfn(M(X_{f \gets X[j,f]}))\big) / n$ \label{line:naive_replacement}
    \EndFor
\EndFor
\State \Return $\{f : \sigma \cdot (e_f - \mathit{base})\}$
\EndFunction
\end{algorithmic}
\end{algorithm}

Non-separable metrics such as F1, Precision, and ROC-AUC must be evaluated on the entire prediction vector at once~\cite{NIPS2014_98053046}. For them, each of the $n!$ permutations can produce a different score. Naively, to compute the expectation over these permutations we need to run $O(n!)$ predictions per feature. We are not aware of an efficient exact algorithm or a hardness result for these metrics. We therefore estimate their EPFI by running PFI with many repeats.

In this paper, we accelerate both approaches: exact \epfi drops from $O(n^2FTD)$ to $O(nTKD)$ and PFI with repeats drops from $O(rnFTD)$ to $O(nrF + nTKD)$, see \cref{tab:complexity}.

\paragraph{Alternatives to PFI.} A limitation of standard PFI is that it perturbs each feature independently of the others. Its permutations can therefore break dependencies between features, creating unrealistic feature combinations and potentially misleading importance estimates~\cite{Gregorutti2017, tol2011}. Conditional permutation methods address this issue by restricting replacements to values that are consistent with the remaining features, thereby better preserving feature dependencies~\cite{Strobl2008,Debeer2020,molnar2024,relative_feature_importance,chamma2023statistically}. We believe that, by carefully characterizing how these methods modify the permutation procedure and making corresponding adjustments to \algname, our framework could potentially be extended to support them. Another alternative is Sobol-MDA, which avoids permutation and instead computes Random Forest predictions that exclude a feature~\cite{benard2022mda}.

\subsection{Partial Dependence Plots of Classifiers}
\label{sec:task_pdp}

A PDP answers a simple question: on average, what would the model predict if every row had the same value $v$ for feature $f$?

\begin{definition}[Partial Dependence]
\label{def:pd}
For a model $M$, a dataset $X$, and a feature $f$, the partial dependence of $f$ at value $v$ is the average prediction when every row's $f$ value is set to $v$:
\begin{equation}
\label{eq:pd}
\mathrm{PD}_f(v) = \operatorname{mean}\big(\linkfn(M(X_{f \gets v}))\big)
\end{equation}
A PDP plots $\mathrm{PD}_f(v)$ over a grid of $G$ values.
\end{definition}

Computed naively, every grid point costs one full-dataset prediction, so plotting all features costs $O(nGFTD)$. Full PDPs evaluate~\cref{eq:pd} at every distinct split threshold in the ensemble, $O(TK)$ values in total, giving a naive complexity of $O(nT^2KD)$.
FastPD and \woodelfpp compute \cref{eq:pd} exactly with substantial speedups. Their key idea is to use the linearity of tree ensembles: raw predictions are sums of leaf values, so averaging can be done separately for each tree. The approach works well on regressors, where the link function $\linkfn$ is the identity.


PDPs for classifiers can be computed with \sckl, which evaluates probability-scale PDPs (via \texttt{response\_method=`predict\_proba'}) by brute force in $O(nGFTD)$ time. We introduce an algorithm that computes PDPs for all features of a decision tree classifier in $O(GF + nTKD)$. This speedup is especially beneficial on high-dimensional data or when using fine-grained grids.


\paragraph{Alternatives to PDP.}
A PDP can hide heterogeneous feature effects across samples and produce unrealistic predictions when features are correlated~\cite{ALE}. ICE plots~\cite{ICE} address the first issue by showing one curve per sample, while ALE~\cite{ALE} addresses the second by aggregating local effects over the conditional distribution. 
Our method also provides ICE plots at no additional cost. 
Other approaches include~\citet{StratPD,iPDP,heiss2026analyzingerrorsourcesglobal}.

\section{The Tool: Left-to-Right Prediction Sweep}
\label{sec:sweep}

\begin{figure*}[p]
\centering
\includegraphics[width=0.95\textwidth]{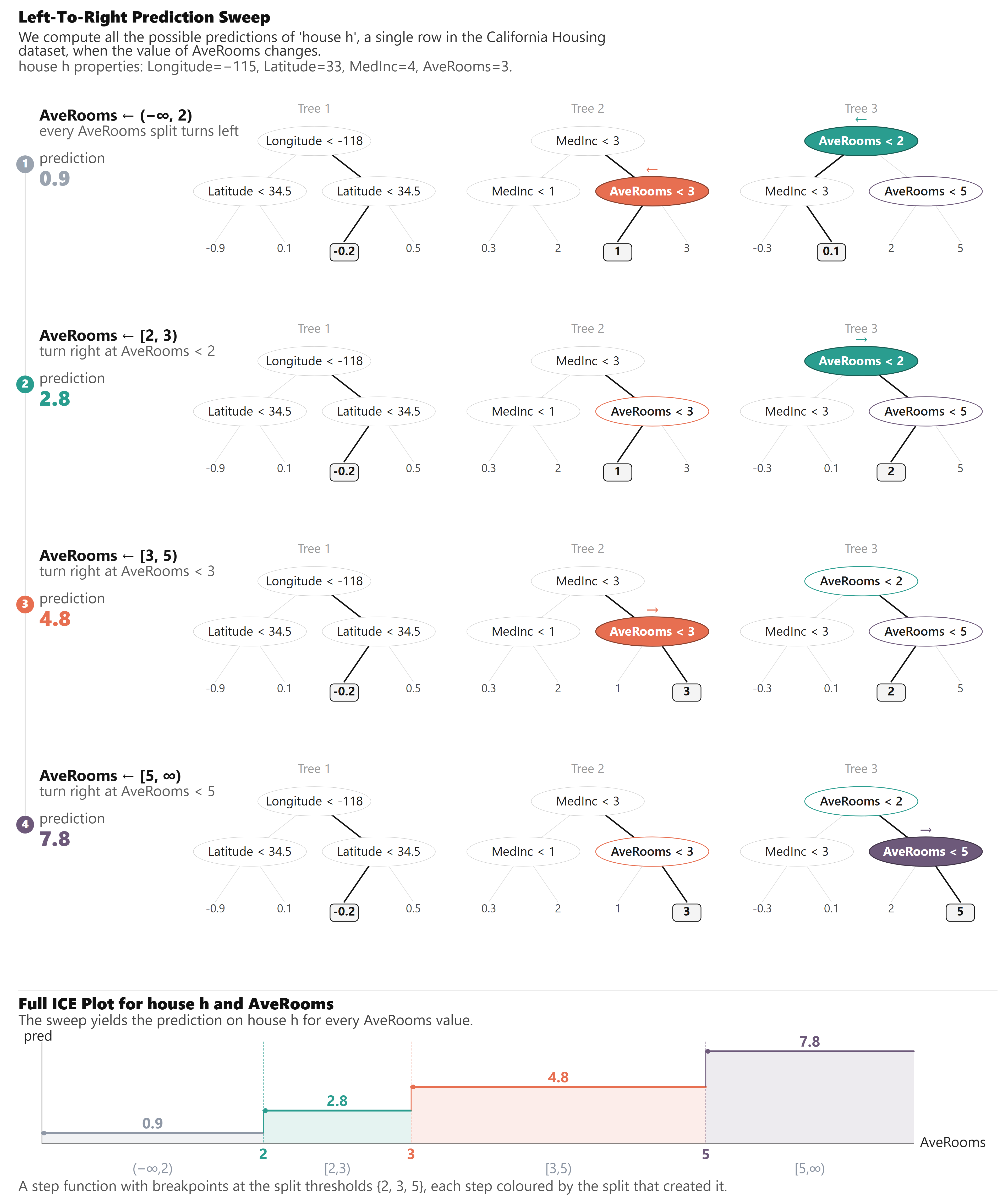}
\caption{
The left-to-right prediction sweep (\cref{alg:sweep}) on a single row. We track one example row and vary a single feature $f$ from a value below its smallest split threshold to a value above its largest. 
We begin with a value of $f$ below its smallest split threshold, so every node that splits on $f$ is traversed to the left. We then process the thresholds of $f$ from smallest to largest. When a threshold is processed, we traverse right at all nodes that use that threshold. The sweep therefore moves gradually from traversing left at every split on $f$ to traversing right at every such split, visiting every prediction the model can produce as $f$ varies. For simplicity, we omit the step that computes the prediction when \texttt{AveRooms} is set to NaN.
}
\label{fig:sweep}
\end{figure*}

We are now ready to present our main tool. Given a row and a feature $f$, the \emph{left-to-right prediction sweep} computes the row's prediction for every possible value of $f$ in a single sweep over the model.

The \emph{TreeSweeper} pseudocode is given in \cref{alg:sweep}. Concretely, the sweep is a generator: for each feature $f$, it yields the raw-margin predictions of the \emph{full model} on the \emph{entire dataset} $X$ for each interval between consecutive split thresholds of $f$. The sweep proceeds in three steps per feature:

\begin{enumerate}[leftmargin=*]
    \item \textbf{Seed.} Compute the predictions for the leftmost interval, where $f$ lies below the smallest threshold and all $f$-splits route left (lines~\ref{line:seed_model}-\ref{line:end_seed_part}). 
    \item \textbf{Telescope.} Walk the thresholds in ascending order. Crossing threshold $th_i$ changes routing only inside the trees that split on $f$ at exactly $th_i$ (lines~\ref{line:telescoping_start}-\ref{line:telescoping_end}). 
    \item \textbf{NaNs.} Missing values are handled as one additional case, computed like the seed, with $f$ set to NaN (lines~\ref{line:nan}-\ref{line:yield_nan}).
\end{enumerate}

The function $\textit{right}(th)$ returns the smallest value routed right: $th$ on a $<$ split (XGBoost) and $th + \epsilon$ (where $\epsilon > 0$ is arbitrarily small) for a $\le$ split (LightGBM). Similarly function $\textit{left}(th)$ returns $th - \epsilon$ on a $<$ split and $th$ on a $\le$ split. The sweep operates on raw predictions: for regressors, these are usually the final predictions, while for classifiers, the sigmoid function must be applied to the returned predictions. 

\begin{algorithm}[t]
\caption{The Left-to-Right Prediction Sweep}
\label{alg:sweep}
\begin{algorithmic}[1]
\Function{TreeSweeper}{$M, X$}
\State $\mathit{orig} \gets M(X)$ \Comment{Raw margins throughout}
\For{$f$ with sorted thresholds $th_1 < \dots < th_{s_f}$} \label{line:thresholds_loop}
    \Statex \Comment{Step 1, seed: all $f$-splits route left}
    \State $\mathcal{T}_f \gets$ trees of $M$ that split on feature $f$ \label{line:seed_model}
    \State $v_0 \gets \textit{left}(th_1)$
    \State $\mathit{run} \gets \mathit{orig} - \mathcal{T}_f(X) + \mathcal{T}_f(X_{f \gets v_0})$ \label{line:seed}
    \Yield{$f,\, v_0,\, \mathit{run}$} \label{line:end_seed_part}
    \Statex \Comment{Step 2, telescope through the thresholds}
    \State $\mathit{prev} \gets v_0$
    \For{$i \gets 1$ \textbf{to} $s_f$} \label{line:telescoping_start}
        \State $\mathcal{T}_{f,i} \gets$ trees of $M$ with a split on $f$ and $th_i$  \label{line:group}
        \State $pred_{right\_turn} \gets \mathcal{T}_{f,i}(X_{f \gets \textit{right}(th_i)})$
        \State $pred_{left\_turn} \gets \mathcal{T}_{f,i}(X_{f \gets \mathit{prev}})$
        \State $\mathit{run} \mathrel{{+}{=}} pred_{right\_turn} - pred_{left\_turn}$ \label{line:telescope}
        \State $\mathit{prev} \gets \textit{right}(th_i)$
        \Yield{$f,\, \textit{right}(th_i),\, \mathit{run}$}
    \EndFor \label{line:telescoping_end}
    \Statex \Comment{Step 3, the NaN case}
    \State $\mathit{run} \gets \mathit{orig} - \mathcal{T}_f(X) + \mathcal{T}_f(X_{f \gets \mathrm{NaN}})$ \label{line:nan}
    \Yield{$f,\, \mathrm{NaN},\, \mathit{run}$} \label{line:yield_nan}
\EndFor
\EndFunction
\end{algorithmic}
\end{algorithm}

\begin{lemma}[Sweep correctness]
\label{lem:sweep}
Let $M$ be a decision tree ensemble and $X$ a dataset. For every tuple $(f,v,\mathit{pred})$ yielded by~\cref{alg:sweep}, we have $M(X_{f \gets v})=\mathit{pred}$.
\end{lemma}

\begin{proof}
First consider the seed value $v_0$, which, in case of a < split, lies below the smallest threshold of $f$ and, in the case of a $\le$ split, is equal to that threshold. Trees that do not split on $f$ are unaffected, while the predictions of all trees that split on $f$ are replaced by their predictions at $v_0$. Thus, the yielded prediction is exact: 
\[M(X_{f \gets v_0}) = M(X) - \mathcal{T}_f(X) + \mathcal{T}_f(X_{f \gets v_0})\] 
The case $v=\mathrm{NaN}$ follows from the same argument.

Now suppose that, before processing threshold $th_i$, $\mathit{run}=M(X_{f\gets\textit{right}(th_{i-1})})$. Moving from $\mathit{prev}=\textit{right}(th_{i-1})$ to $v=\textit{right}(th_i)$ can affect only trees containing a split on $f$ at threshold $th_i$. Line~\ref{line:telescope} subtracts the predictions of exactly these trees at $\mathit{prev}$ and adds their predictions at $\textit{right}(th_i)$. Therefore,
\[
M(X_{f\gets v}) = run - \mathcal{T}_{f,i}(X_{f \gets \mathit{prev}}) + \mathcal{T}_{f,i}(X_{f \gets v})
\]
The result follows by induction over the thresholds.
\end{proof}

\paragraph{Complexity.}
Each node causes only a constant number of predictions on its tree: once for the original model prediction, twice for the seed, twice for the NaN case, and twice when processing its threshold. Since there are $O(TK)$ nodes and each tree prediction takes $O(nD)$ time, the total complexity over all features is $O(nTKD)$. 

\subsection{v2: A Faster Approach}
\label{sec:v2}

In~\cref{alg:sweep} (v1), we consider every node that splits on feature $f$. For a given row, many of these nodes can be skipped.
Let $n_{f_i}$ be the first node that splits on $f$ along the prediction path of row $r$ in tree $t$. The path up to $n_{f_i}$ depends only on the other features, so we can skip splits on $f$ outside the subtree rooted at $n_{f_i}$. For example, in~\cref{fig:sweep}, if the house's $\texttt{MedInc}$ value were $2$ instead of $4$, its prediction path in Tree~2 would go left at ``$\texttt{MedInc}<3$'' and would not reach the split ``$\texttt{AveRooms}<3$''. Changing $\texttt{AveRooms}$ across that threshold would have no effect on the prediction, and the split can be skipped.

Our \emph{v2} algorithm skips these nodes. We compute the values one row at a time. For each row, we begin by marking the nodes on its prediction path as nodes that cannot be skipped. Whenever changing the traversal at a visited split on $f$ leads to a previously unseen node that also splits on $f$, we add that node to the set of nodes to process. In the worst case, when all nodes split on the same feature, this procedure discovers all $O(TK)$ nodes and takes $O(nTKD)$ time. So \emph{v2} has the same complexity as \emph{v1}. Typically, far fewer nodes are visited. In the best case, each feature appears at most once on any prediction path, so only the nodes on this path need to be processed and the complexity is $O(nTD^2)$.

The optimization depends on each row's prediction path. We implemented the row-wise sweep in Numba~\cite{numba} and adapted~\cref{alg:epfi} and~\cref{alg:pdp} in~\cref{sec:applications} accordingly. Despite losing vectorization, the v2 algorithms were roughly an order of magnitude faster than their \cref{alg:sweep}-based counterparts on large datasets in the experiments reported in~\cref{sec:experiments}.

\section{Our Algorithms}
\label{sec:applications}

\subsection{Exact EPFI for Separable Metrics}
\label{sec:ePFI_exact}

We now formalize the collapse promised in \cref{sec:task_PFI} and compute \epfi exactly for every separable metric (\cref{def:separable}).

\begin{theorem}[$n$-Replacement Expectation]
\label{thm:nreplacement}

Let $M$ be a tree ensemble with link function $\linkfn$, $\evalf$ a separable metric, $f$ a feature, and $\pi$ a uniformly random permutation. Let $X^{f,\pi}$ denote $X$ with column $f$ permuted by $\pi$. The $s_f$ thresholds of $f$ split the real line into $s_f+1$ intervals, which together with a NaN bin form bins $b = 1, \dots, s_f+2$. Let $c_b = |X[v_f \in b]|$ be the number of rows whose $f$ value $v_f$ lies in bin $b$, and let $P_b = M(X_{f \gets v})$ for any $v$ in bin $b$. Then
\begin{equation}
\label{eq:nreplacement}
\mathbb{E}_{\pi}\Big[\evalf\big(y, \linkfn(M(X^{f,\pi}))\big)\Big] = \sum_{b} \frac{c_b}{n}\, \evalf\big(y, \linkfn(P_b)\big)
\end{equation}
\end{theorem}

The proof follows from linearity of expectation, the uniform distribution over permutations, and the tree’s stepwise prediction function (see~\cref{sec:proof_nreplacement}).

\Cref{thm:nreplacement} makes exact \epfi a simple consumer of the sweep. We first count how many rows fall in each threshold interval, $c_b = |X[v_f \in b]|$, and then factor the score yielded for each interval by $c_b/n$. Lines~\ref{line:ePFI_sweep_for}-\ref{line:weighted} of~\cref{alg:epfi} compute exactly the expression in~\cref{eq:nreplacement}. The algorithm performs $O(n)$ additional work per sweep output, so its worst-case time complexity remains $O(nTKD)$. Since outputs are processed one interval at a time, the working memory is $O(n)$. 

\begin{algorithm}[t]
\caption{Exact \epfi for a separable metric}
\label{alg:epfi}
\begin{algorithmic}[1]
\Function{FastEPFI}{$M, X, y, \evalf$}
\State $\mathit{base} \gets \evalf(y, \linkfn(M(X)))$
\For{each feature $f$}
    \State $c_f \gets$ bin counts of $X[f]$ at $f$'s thresholds \label{line:vc}
    \State $e_f \gets 0$
\EndFor
\For{$(f, v, \mathit{preds})$ \textbf{in} \Call{TreeSweeper}{$M, X$}} \label{line:ePFI_sweep_for}
    \State $e_f \gets e_f + \evalf(y, \linkfn(\mathit{preds})) \cdot c_f[v] \,/\, n$ \label{line:weighted}
\EndFor
\State \Return $\{f : \sigma \cdot (e_f - \mathit{base})\}$ \Comment{$\sigma$ flips the sign for greater-is-better metrics}
\EndFunction
\end{algorithmic}
\end{algorithm}

\subsection{PFI with Repeats for Non-Separable Metrics}
\label{sec:pfi_repeats}

For PFI with $r$ repetitions, we run the sweep once, cache all its predictions, and reuse them in each of the $r$ repetitions (\cref{alg:pfi_repeats}). $\mathit{bin}_f(v)$ is the index of the bin of $v$, as in~\cref{thm:nreplacement}, applied elementwise to vectors. Using the cache, each repetition costs $O(n)$ per feature for Precision and F1, and $O(n\log n)$ for ROC-AUC, which requires sorting, for a total of $O(nrF+nTKD)$ and $O(nrF\log n+nTKD)$, respectively. Its main drawback is the $O(nTK)$ memory required to cache the predictions.

\begin{algorithm}[t]
\caption{Fast PFI with repeats}
\label{alg:pfi_repeats}
\begin{algorithmic}[1]
\Function{FastPFIWithRepeats}{$M, X, y, \evalf, r$}
\State $\mathit{base} \gets \evalf(y, \linkfn(M(X)))$
\For{$(f, v, \mathit{preds})$ \textbf{in} \Call{TreeSweeper}{$M, X$}}
    \State $P_f[:, \mathit{bin}_f(v)] \gets \mathit{preds}$ \Comment{One column per bin}
\EndFor
\For{each feature $f$}
    \State $B \gets \mathit{bin}_f(X[f])$, \ $e_f \gets 0$ \Comment{Bin of each row}
    \For{$j \gets 1$ \textbf{to} $r$}
        \State draw a uniformly random permutation $\pi$
        \State $\hat{y} \gets \big(P_f[i, B_{\pi(i)}]\big)_{i=1}^{n}$ \label{line:gather}
        \State $e_f \gets e_f + \evalf(y, \linkfn(\hat{y})) / r$
    \EndFor
\EndFor
\State \Return $\{f : \sigma \cdot (e_f - \mathit{base})\}$
\EndFunction
\end{algorithmic}
\end{algorithm}

\subsection{Full PDPs for Regressors and Classifiers}
\label{sec:pdp_classifiers}

The full PDP becomes a one-line consumer of the sweep:
\begin{equation}
\label{eq:pdp}
\mathrm{PDP}_f(v) = \operatorname{mean}\big(\linkfn(P_v)\big)
\end{equation}
where $(f, v, P_v)$ is a tuple yielded by the sweep. For classifiers, the link function $\linkfn$ is applied to each raw prediction before averaging. This gives the correct probability-scale PDP. \Cref{alg:pdp} presents the procedure. The sweep dominates its cost, giving $O(nTKD)$ time and $O(n)$ working memory. 
A grid-based PDP can be extracted from the full curve in $O(GF)$ time by mapping each grid point to the next larger split threshold, yielding a total complexity of $O(GF+nTKD)$.

\begin{algorithm}[t]
\caption{Fast full PDPs for regressors and classifiers}
\label{alg:pdp}
\begin{algorithmic}[1]
\Function{FastFullPDP}{$M, X$}
\For{$(f, v, \mathit{preds})$ \textbf{in} \Call{TreeSweeper}{$M, X$}}
    \State $\mathrm{PDP}_f[v] \gets \operatorname{mean}(\linkfn(\mathit{preds}))$ 
\EndFor
\State \Return $\mathrm{PDP}$
\EndFunction
\end{algorithmic}
\end{algorithm}

\section{Experimental Results}
\label{sec:experiments}

\begin{table}[t]
\centering
\setlength{\tabcolsep}{4pt}
\renewcommand{\arraystretch}{1.15}
\captionsetup[subtable]{font=normalsize}

\begin{subtable}{\columnwidth}
\centering
\begin{tabularx}{\columnwidth}{X|l|r|r|r}
\textbf{Dataset} & \textbf{Metric} & \textbf{v1} & \textbf{v2} & \textbf{Naive} \\
\hline
Breast Cancer & Accuracy & 0.18 s & 0.01 s & 94 s \\
Housing & $R^2$ & 36.8 s & 2.3 s & 13.9 hours \\
MiniBooNE & Accuracy & 446.1 s & 18.7 s & 130 days* \\
YearMSD & $R^2$ & 1322.4 s & 45.2 s & 3.5 years* \\
\end{tabularx}
\caption{Exact \epfi}
\label{tab:results-efpi}
\end{subtable}

\vspace{0.8em}

\begin{subtable}{\columnwidth}
\centering
\begin{tabularx}{\columnwidth}{X|l|r|r|r}
\textbf{Dataset} & \textbf{Metric} & \textbf{v1} & \textbf{v2} & \textbf{sklearn} \\
\hline
Breast Cancer & F1 & 0.33 s & 0.02 s & 1.04 s \\
Housing & Pearson & 36.8 s & 2.8 s & 1.9 s \\
MiniBooNE & F1 & 446.5 s & 54.1 s & 94.8 s \\
YearMSD & Pearson & 1346.3 s & 150.1 s & 7.3 min \\
\end{tabularx}
\caption{PFI with $r=5$ repeats}
\label{tab:results-pfi}
\end{subtable}

\vspace{0.8em}

\begin{subtable}{\columnwidth}
\centering
\begin{tabularx}{\columnwidth}{X|r|r|r|r}
\textbf{Dataset} & \textbf{v1} & \textbf{v2} & \textbf{sklearn} & \textbf{W++} \\
\hline
Breast Cancer & 0.18 s & 0.01 s & 0.66 s & $\times$ \\
Housing & 35.9 s & 2.1 s & 79.1 s & 3.4 s \\
MiniBooNE & 444.9 s & 19.5 s & 24.5 min & $\times$ \\
YearMSD & 1319.4 s & 45.0 s & 1.2 hours & 26.4 s \\
\end{tabularx}
\caption{Full PDP}
\label{tab:results-pdp}
\end{subtable}
\caption{Runtimes of the three tasks on the four datasets. v1 is Alg.~2 and v2 its row-wise variant (Sect.~3.1). Values marked with * are estimated (\cref{sec:estimation_appendix}). W++ is \textsc{Woodelf}++, which supports only regressors ($\times$ marks classifiers).}
\label{tab:results}
\end{table}

\begin{table}[t]
\centering
\setlength{\tabcolsep}{4pt}
\begin{tabular}{l|r|r|l}
\textbf{Dataset} & \textbf{Rows} & \textbf{Features} & \textbf{Task} \\
\hline
Breast Cancer & \num{569} & 30 & classification \\
Housing & \num{20640} & 8 & regression \\
MiniBooNE & \num{130064} & 50 & classification \\
YearMSD & \num{300000} & 90 & regression \\
\end{tabular}
\caption{Sizes and prediction tasks of the benchmark datasets: Breast Cancer~\cite{breast_cancer}, California Housing~\cite{calhousing_dataset}, MiniBooNE~\cite{miniboone_dataset}, and YearMSD~\cite{yearmsd_dataset}.}
\label{tab:datasets}
\end{table}

\begin{table}[t]
\centering
\setlength{\tabcolsep}{4pt}
\renewcommand{\arraystretch}{1.15}
\begin{tabularx}{\columnwidth}{X|l|r|r}
\textbf{Dataset} & \textbf{Metric} & \makecell[r]{\textbf{v2 exact}\\\textbf{EPFI}} & \makecell[r]{\textbf{sklearn PFI}\\\textbf{with $r=5$ repeats}} \\
\hline
Breast Cancer & Accuracy & 0.01 s & 0.8 s \\
Housing & $R^2$ & 2.3 s & 1.9 s \\
MiniBooNE & Accuracy & 18.7 s & 91.4 s \\
YearMSD & $R^2$ & 45.2 s & 7.3 min \\
\end{tabularx}
\caption{Runtime of exact \epfi (v2) and of \sckl's PFI with $r=5$ repeats under the same metric.}
\label{tab:same-metric}
\end{table}

We introduce the \texttt{TreeSweeper}\footnote{\url{https://github.com/ron-wettenstein/TreeSweeper}} package, which supports XGBoost, LightGBM, and scikit-learn models and provides two implementations of our algorithms:
\begin{itemize}
    \item \emph{v1} implements~\cref{alg:sweep}, processes the entire dataset using NumPy, and uses Treelite~\cite{Cho2018} to evaluate selected subsets of trees.
    \item \emph{v2} implements the row-wise approach from~\cref{sec:v2} efficiently using Numba. In our experiments, its first call incurs a one-time Numba import and compilation overhead of approximately eight seconds. Since this cost is amortized over subsequent calls, we exclude it from the reported runtimes. Including this one-time cost is reasonable when only a single computation is run per session. In that case, \emph{v1} is preferable to \emph{v2} on very small datasets such as Breast Cancer.
\end{itemize}

We evaluate \algname on the four public datasets presented in~\cref{tab:datasets}. On each dataset we train an XGBoost model (100 trees, depth 6) and use the full dataset for the PFI or PDP computation. Experiments were conducted on standard Google Colab CPU machines, with parallelization disabled for all approaches. All notebooks are publicly available\footnote{\url{https://github.com/ron-wettenstein/WoodelfExperiments}}. The results are provided in~\cref{tab:results}. 

Our \emph{v2} algorithm computes exact \epfi efficiently, outperforming the naive exact approach on every dataset and achieving a speedup of over six orders of magnitude on YearMSD. 

More surprisingly, on Breast Cancer, MiniBooNE, and YearMSD it is even faster than \sckl's \texttt{permutation\_importance} with the default five repeats and the same metric (\cref{tab:same-metric}). In fact, in our runs, even a single \sckl repeat was not faster than \emph{v2} on these datasets. For tree ensembles, this removes the trade-off between runtime and estimation accuracy: \emph{v2} computes the expectation over all permutations in less time than the standard method takes to estimate it using only five permutations.

For repeated PFI (\cref{tab:results-pfi}), v2 outperforms \sckl on every dataset except Housing, which has only eight features. For full PDPs (\cref{tab:results-pdp}), v2 outperforms \sckl and is comparable to \woodelfpp. Its main advantage appears on classifiers, which \woodelfpp does not support.



In the appendices below, we verify correctness against \sckl and the naive methods, measure our memory usage, and report runtimes for tree depths 6 to 30.

\section{Limitations and Future Work}
\label{sec:limitations}

\paragraph{Categorical features.} The sweep iterates over thresholds in ascending order, traversing right instead of left one threshold at a time. This requires a total order over a feature's thresholds. Categorical splits can not be ordered in this sense and thus are not supported in the current formulation. We believe the same ideas may still improve over the naive cost for categorical features, with partial-ordering schemes over categories being one promising direction.

\paragraph{Memory of PFI with repeats.} \cref{alg:pfi_repeats} requires $O(nTK)$ space in the worst case, limiting use on large datasets. Future work could explore better algorithms or hybrid approaches that use a different method for features with many split values.

\paragraph{Multiclass classification.} Our formulation supports any link function $\linkfn$, including a softmax link over per-class margins. In this work, we support the identity link of standard regression, the sigmoid link of binary classification, and the exponential link of the Poisson, gamma, and Tweedie objectives. We leave multiclass support to future work.


\paragraph{Supporting perturbation approaches.} Some faithfulness metrics add noise to a feature instead of permuting it, such as PGI~\cite{pgi}, whose squared variant is computable exactly for tree ensembles in $O(nT^2 K^2 F)$~\cite{gajewski2025accurate}. PGI is separable (\cref{def:separable}), so \algname already handles it under permutation, and whether the same sweep extends to perturbation is an interesting direction.

\section{Conclusion}
\label{sec:conclusion}

In this work, we introduced \algname, an efficient framework for permutation-based explainability in decision tree ensembles. A tree ensemble is a step function of each feature, so one sweep over its thresholds yields all possible predictions. From this sweep we compute exact Expected Permutation Feature Importance (EPFI) for separable metrics in $O(nTKD)$, accelerate repeated PFI, and give exact classifier PDPs. In our experiments, \algname achieves speedups of more than six orders of magnitude over naive exact EPFI and, notably, computes the exact expected importance faster than standard implementations estimate it using only five random permutations. 


\section*{Acknowledgments}

This work was supported in part by the Israel Science Foundation grant 2410/22.

\bibliography{fastepfi}

\clearpage
\appendix

\begin{table*}[t]
\centering
\setlength{\tabcolsep}{6pt}
\renewcommand{\arraystretch}{1.15}
\begin{tabular}{l|r|r|r|r|r|r}
\textbf{Dataset} & \textbf{$n$} & \textbf{$F_{\mathrm{active}}$} & \textbf{$t_{\mathrm{predict}}$} & \textbf{$t_{\mathrm{metric}}$} & \textbf{Estimated time} & \textbf{Actual time} \\
\hline
Breast Cancer & \num{569} & 26 & 5.29 ms & 0.013 ms & 78 s & 94 s \\
Housing & \num{20640} & 8 & 268.23 ms & 0.071 ms & 12.3 hours & 13.9 hours \\
MiniBooNE & \num{130064} & 50 & 1.73 s & 0.308 ms & 130 days & n/a \\
YearMSD & \num{300000} & 90 & 4.07 s & 1.438 ms & 3.5 years & n/a \\
\end{tabular}
\caption{Estimated runtime of naive exact \epfi using $n \cdot F_{\mathrm{active}} \cdot (t_{\mathrm{predict}} + t_{\mathrm{metric}})$. Prediction and metric times are measured on the same machine as the benchmarks and taken as the best of 5 repetitions. The estimate lower-bounds the fully executed naive runtime on Breast Cancer and California Housing. For MiniBooNE and YearMSD, running the full naive method is infeasible, and the estimated runtimes correspond to the starred entries in \cref{tab:results}. }
\label{tab:estimation}
\end{table*}

\section{Proof of the $n$-Replacement Theorem}
\label[appendix]{sec:proof_nreplacement}

\begin{proof}[Proof of \cref{thm:nreplacement}]
Let $\pi$ be a uniformly random permutation of $\{1,\dots,n\}$ and write $\hat{y}^{\pi} = \linkfn\big(M(X^{f,\pi})\big)$ for the linked prediction vector under the permuted data, so that the left side of \cref{eq:nreplacement} is $\mathbb{E}_{\pi}\big[\evalf(y, \hat{y}^{\pi})\big]$. Let $x_i$ denote row $i$ of $X$, and let $x_i^{f \gets v}$ denote $x_i$ with its $f$ entry set to $v$. For rows $i$ and $j$ of $X$, write
\begin{equation}
\label{eq:proof_replacement}
\hat{y}^{(j)}_i = \linkfn\big(M(x_i^{f \gets X[j,f]})\big)
\end{equation}
for the linked prediction of row $i$ when its $f$ value is replaced by the $f$ value of row $j$. A tree ensemble predicts every row independently of the others, and the link applies elementwise. Row $i$ of $X^{f,\pi}$ is $x_i^{f \gets X[\pi(i),f]}$, so entry $i$ of $\hat{y}^{\pi}$ depends on $\pi$ only through the index $\pi(i)$:
\begin{equation}
\label{eq:proof_rowwise}
\hat{y}^{\pi}_i = \linkfn\big(M(x_i^{f \gets X[\pi(i),f]})\big) = \hat{y}^{(\pi(i))}_i.
\end{equation}
By separability (\cref{eq:separable}),
\begin{equation}
\label{eq:proof_sep}
\evalf(y, \hat{y}^{\pi}) = \alpha(y) + \beta(y) \sum_{i=1}^{n} g(y_i, \hat{y}^{\pi}_i).
\end{equation}
Taking expectation of \cref{eq:proof_sep} and using the linearity of expectations,
\begin{equation}
\label{eq:proof_linearity}
\mathbb{E}_{\pi}\big[\evalf(y, \hat{y}^{\pi})\big] = \alpha(y) + \beta(y) \sum_{i=1}^{n} \mathbb{E}_{\pi}\big[g(y_i, \hat{y}^{\pi}_i)\big].
\end{equation}
The permutation makes the replacements of different rows dependent (they form a matching without repetition), but linearity of expectation is indifferent to that dependence. Only the marginal distribution of each $\pi(i)$ matters (\cref{eq:proof_rowwise}), and for a uniformly random permutation that marginal is uniform over $\{1,\dots,n\}$. Hence
\begin{equation}
\label{eq:proof_g_uniform}
\mathbb{E}_{\pi}\big[g(y_i, \hat{y}^{\pi}_i)\big] = \frac{1}{n} \sum_{j=1}^{n} g\big(y_i, \hat{y}^{(j)}_i\big).
\end{equation}

We now group the replacement values $X[1,f],\dots,X[n,f]$ according to the intervals induced by the thresholds of $f$. Since a tree ensemble is a step function with respect to $f$, its prediction changes only when $f$ crosses a split threshold and remains constant within each interval. Let $c_b$ be the number of replacement values that fall in interval $b$. Every value in interval $b$ therefore gives row $i$ the same raw prediction $P_{b,i}$, and hence the same linked prediction $\linkfn(P_{b,i})$. Thus, the $c_b$ corresponding terms are identical, and
\begin{equation}
\label{eq:g_binned}
\sum_{j=1}^{n} g\bigl(y_i,\hat{y}^{(j)}_i\bigr)
=
\sum_b c_b \cdot g\bigl(y_i,\linkfn(P_{b,i})\bigr).
\end{equation}
Substituting this identity and \cref{eq:proof_g_uniform} into \cref{eq:proof_linearity} gives the following expression:


\begin{equation}
\label{eq:proof_substituted}
\mathbb{E}_{\pi}\big[\evalf(y, \hat{y}^{\pi})\big] = \alpha(y) + \beta(y) \sum_{i=1}^{n} \sum_{b} \frac{c_b}{n}\, g\big(y_i, \linkfn(P_{b,i})\big).
\end{equation}
Exchanging the sums and using the identity $\sum_b c_b = n$ to distribute $\alpha(y)$ across the bins,
\begin{equation}
\label{eq:proof_regrouped}
\mathbb{E}_{\pi}\big[\evalf(y, \hat{y}^{\pi})\big]
= \sum_{b} \frac{c_b}{n} \Big( \alpha(y) + \beta(y) \sum_{i=1}^{n} g\big(y_i, \linkfn(P_{b,i})\big) \Big).
\end{equation}
By the separable form in~\cref{eq:separable}, the expression inside the parentheses is exactly $\evalf(y,\linkfn(P_b))$:
\[
\mathbb{E}_{\pi}\Big[\evalf\big(y, \linkfn(M(X^{f,\pi}))\big)\Big] = \sum_{b} \frac{c_b}{n}\, \evalf\big(y, \linkfn(P_b)\big)
\]
Which is exactly \cref{eq:nreplacement}.
\end{proof}

\section{Estimating Naive EPFI on Large Datasets}
\label[appendix]{sec:estimation_appendix}

Running the naive EPFI approach on the larger datasets is infeasible, so \cref{tab:results} reports estimates marked with *.

The estimation of naive exact \epfi counts only the essential work of the naive method: it performs exactly $n \cdot F_{\mathrm{active}}$ full-dataset predictions and metric evaluations, where $F_{\mathrm{active}}$ is the number of features the model actually uses. We therefore time one real full-dataset prediction and one metric evaluation on the same machine and multiply:
\[
\mathrm{naive} \approx n \cdot F_{\mathrm{active}} \cdot (t_{\mathrm{predict}} + t_{\mathrm{metric}}).
\]

\cref{tab:estimation} reports the estimated naive \epfi runtime for all datasets and, where full execution is feasible, compares it with the actual runtime. On Breast Cancer and California Housing, the actual runtime is about $1.2\times$ and $1.1\times$ the estimate, respectively. The difference is expected because the estimate ignores overhead such as Python loops, array construction and copying, model-call dispatch, and memory allocation. In addition, $t_{\mathrm{predict}}$ and $t_{\mathrm{metric}}$ are each measured 5 times, and we use the shortest measured time for each, further biasing the estimate downward. Both choices are intentionally conservative, making the reported speedups of \algname, conservative rather than inflated.

\section{Empirical Correctness Verification}
\label{sec:verification_appendix}

We establish correctness across a matrix of twelve model configurations: XGBoost regression and binary classification with and without missing values, together with LightGBM, HistGradientBoosting, RandomForest, and ExtraTrees, each in a regression and a binary variant.

All checks run on small synthetic datasets: $n = 400$ rows of five independent standard-normal features, regression targets from a smooth nonlinear signal and binary labels from a logistic model, both with feature interactions

\paragraph{Internal brute-force oracles.}
These oracles compute each quantity the naive way, running the \emph{full} model on the \emph{full} dataset once per feature shuffle (for PFI) or per constant-value assignment (for exact \epfi and PDPs). They share our \texttt{float64} prediction backend, so agreement is essentially exact: across all three tasks below, the difference between the naive and fast implementations stays below $10^{-10}$.
\begin{enumerate}
    \item \textbf{Exact \epfi.} We compare \cref{alg:epfi} against our implementation of the naive \cref{alg:epfi_naive}, on every row-linear metric (MSE, MAE, $R^2$, LogLoss, Accuracy, Recall) and every model configuration.
    \item \textbf{Repeated (sampled) PFI.} We compare \cref{alg:pfi_repeats} against the naive implementation. Both approaches shuffle the column with the same seed. We compare their results on the F1 and Precision metrics.
    \item \textbf{Full PDPs.} We compare \cref{alg:pdp} with a naive full-PDP oracle that, for each feature $f$, sets $X[f]=th$ for every threshold $th$ of that feature and runs model predictions to compute the corresponding PDP value.
\end{enumerate}

\paragraph{Correctness against scikit-learn.}
We also compare our results with \sckl.

\begin{enumerate}
    \item \textbf{\epfi.} \sckl does not compute \epfi directly. As a sanity check, we run \sckl's \texttt{permutation\_importance} with  $50$ repeats (\texttt{n\_repeats=50}) on both regression and classification tasks. With enough repetitions, repeated PFI approaches the expected PFI value. The \sckl results and the exact \epfi values computed by \algname agree within an absolute tolerance of $10^{-2}$.
    \item \textbf{Repeated PFI.} We compare \cref{alg:pfi_repeats} with \sckl's \texttt{permutation\_importance}, using \texttt{n\_repeats=50}. Although the two methods use different random permutations, both estimate the same expected PFI value, and their results agree within $10^{-2}$.
    \item \textbf{Partial dependence.} We compare our PDP values with \sckl's \texttt{partial\_dependence} at every observed feature value across all twelve configurations. The results agree within $10^{-5}$. The difference from the $10^{-10}$ agreement with the naive oracle is due to \sckl using \texttt{float32}, which introduces larger floating-point arithmetic errors than \texttt{float64}.
\end{enumerate}

All of these checks live in a single test module, \texttt{tests/test\_correctness.py}, and run continuously as part of the package's automated test suite.

\section{Memory Usage}
\label{sec:memory_appendix}

Beyond runtime, a practitioner also cares about how much RAM each method needs. This is especially true for PFI with repeats, whose $O(nTK)$ prediction cache is the memory limitation we flag in \cref{sec:limitations}. This appendix measures the peak working-set memory of both implementations across all three tasks, so that the theoretical space bounds can be checked against what the algorithms actually consume in practice.

\paragraph{Measurement methodology.} Most of the memory that matters here is allocated outside the CPython heap, inside XGBoost, Treelite's GTIL interpreter, and Numba's JIT-compiled kernels. Python-level tools such as \texttt{tracemalloc} cannot see this memory, so we measure it at the operating-system level instead, reading each process's peak working-set size (psutil's \texttt{memory\_info().peak\_wset} on Windows, \texttt{resource.getrusage(\dots).ru\_maxrss} on Linux). This value is a running maximum that the kernel maintains continuously and precisely. Freed memory is essentially never returned to the operating system, so measuring several operations inside one process would report only the maximum over all of them. We therefore run each (dataset, task, engine) configuration in its own freshly spawned subprocess, so that every reading reflects a single operation. Within each subprocess, we record memory before and after the measured call. The \emph{base} columns report the memory needed to load the data and hold the model, while the \emph{alg} columns report the additional peak memory used by the algorithm. For v2 the \emph{alg} RAM reading bundles in Numba's one-time JIT-compilation cost, which we find dominates the algorithm figure on small datasets and is increasingly amortized as the data grows.

\begin{table}[t]
\centering
\setlength{\tabcolsep}{4pt}
\renewcommand{\arraystretch}{1.15}
\captionsetup[subtable]{font=normalsize}

\begin{subtable}{\columnwidth}
\centering
\begin{tabularx}{\columnwidth}{X|r|r|r|r}
 & \multicolumn{2}{c|}{\textbf{base (MB)}} & \multicolumn{2}{c}{\textbf{alg (MB)}} \\
\textbf{Dataset} & \textbf{v1} & \textbf{v2} & \textbf{v1} & \textbf{v2} \\
\hline
Breast Cancer & 227.2 & 224.7 & 0.0 & 124.6 \\
Housing & 224.8 & 224.5 & 16.4 & 104.6 \\
MiniBooNE & 306.4 & 306.6 & 173.9 & 207.0 \\
YearMSD & 533.9 & 533.7 & 604.7 & 550.9 \\
\end{tabularx}
\caption{Exact \epfi}
\label{tab:memory-efpi}
\end{subtable}

\vspace{0.8em}

\begin{subtable}{\columnwidth}
\centering
\begin{tabularx}{\columnwidth}{X|r|r|r|r}
 & \multicolumn{2}{c|}{\textbf{base (MB)}} & \multicolumn{2}{c}{\textbf{alg (MB)}} \\
\textbf{Dataset} & \textbf{v1} & \textbf{v2} & \textbf{v1} & \textbf{v2} \\
\hline
Breast Cancer & 224.6 & 224.8 & 0.0 & 111.1 \\
Housing & 224.6 & 224.6 & 136.3 & 183.6 \\
MiniBooNE & 306.3 & 306.4 & 585.9 & 469.3 \\
YearMSD & 534.0 & 533.9 & 1771.8 & 1256.9 \\
\end{tabularx}
\caption{PFI with $r=5$ repeats}
\label{tab:memory-pfi}
\end{subtable}

\vspace{0.8em}

\begin{subtable}{\columnwidth}
\centering
\begin{tabularx}{\columnwidth}{X|r|r|r|r}
 & \multicolumn{2}{c|}{\textbf{base (MB)}} & \multicolumn{2}{c}{\textbf{alg (MB)}} \\
\textbf{Dataset} & \textbf{v1} & \textbf{v2} & \textbf{v1} & \textbf{v2} \\
\hline
Breast Cancer & 224.8 & 224.8 & 0.0 & 98.6 \\
Housing & 224.4 & 224.7 & 15.9 & 103.0 \\
MiniBooNE & 306.0 & 305.7 & 173.5 & 130.3 \\
YearMSD & 533.7 & 534.1 & 604.4 & 334.9 \\
\end{tabularx}
\caption{Full PDP}
\label{tab:memory-pdp}
\end{subtable}
\caption{Peak RAM usage of the three tasks on the datasets of \cref{tab:datasets}, laid out to mirror \cref{tab:results}. The \emph{base} columns are the working set after loading the data and training the model, and the \emph{alg} columns are the additional peak working set the measured call adds on top of that base, which is de facto the memory the algorithm itself uses. v1 is the sweep of \cref{alg:sweep} and v2 is its row-wise Numba variant (\cref{sec:v2}). All figures are cold readings with no warm-up, so v2's \emph{alg} column includes Numba's one-time JIT-compilation cost. A v1 \emph{alg} value of $0.0$ means the call's peak working set never exceeded the base already established by loading the model.}
\label{tab:memory}
\end{table}

The base columns are effectively identical between v1 and v2, as expected, since both load the same data and train the same model. The story is in the alg columns. On the Breast Cancer dataset, v1 adds no measurable memory: its peak working set never rises above the base that loading the model already established. v2's alg cost sits at around 110 MB on Breast Cancer across all three tasks, which is the fixed footprint of Numba's JIT compilation rather than any data-dependent work. That fixed cost is why v2 looks more memory-hungry than v1 on the small and medium datasets, and it is increasingly amortized as the data grows. 

On the largest dataset, YearMSD, v2's alg figure falls below v1's on all three tasks, since the row-wise variant streams over rows instead of materializing full-dataset intermediates. The same holds on MiniBooNE for PFI with repeats and Full PDP. Only for Exact \epfi on MiniBooNE does v2's fixed JIT footprint still leave it slightly above v1 (207.0 against 173.9 MB). The heaviest task is PFI with repeats, where both versions pay for the $O(nTK)$ prediction cache that the repeats reuse (\cref{alg:pfi_repeats}), pushing YearMSD past 1 GB of algorithm working set for both (with 1771.8 MB for v1 and 1256.9 MB for v2).

\section{An Extended Table 3}
\label{sec:extended_table3_appendix}

\Cref{tab:results-extended} extends \cref{tab:results} in two ways. 
\begin{enumerate}
    \item It reports the mean runtime over five runs, together with the standard deviation over these runs. Before the five runs of each cell, the method made one untimed warm-up call on \num{10000} random rows, which absorbs the one-time Numba import and compilation cost of \emph{v2}. Cells that are too slow to repeat (\emph{v1} on MiniBooNE and YearMSD, and \sckl on these datasets in (b) and (c)) keep the single runtime of \cref{tab:results}, without a $\pm$. The Naive column also repeats \cref{tab:results}.
    \item \cref{tab:ext-pdp} adds FastPD~\cite{FastPD} as another full PDP baseline.
\end{enumerate}
All runs used a Google Colab CPU machine (Intel Xeon @ 2.20GHz, 2 logical cores, 13.6 GB RAM), with parallelization disabled as in~\cref{sec:experiments}.

\begin{table*}[t]
\centering
\setlength{\tabcolsep}{6pt}
\renewcommand{\arraystretch}{1.15}
\captionsetup[subtable]{font=normalsize}

\begin{subtable}{\textwidth}
\centering
\begin{tabular}{l|l|r|r|r}
\textbf{Dataset} & \textbf{Metric} & \textbf{v1} & \textbf{v2} & \textbf{Naive} \\
\hline
Breast Cancer & Accuracy & $0.34 \pm 0.08$ s & $0.016 \pm 0.001$ s & 94 s \\
Housing & $R^2$ & $39.3 \pm 0.1$ s & $2.50 \pm 0.21$ s & 13.9 hours \\
MiniBooNE & Accuracy & 446.1 s & $21.4 \pm 0.4$ s & 130 days* \\
YearMSD & $R^2$ & 1322.4 s & $50.5 \pm 0.3$ s & 3.5 years* \\
\end{tabular}
\caption{Exact \epfi}
\label{tab:ext-efpi}
\end{subtable}

\vspace{0.8em}

\begin{subtable}{\textwidth}
\centering
\begin{tabular}{l|l|r|r|r}
\textbf{Dataset} & \textbf{Metric} & \textbf{v1} & \textbf{v2} & \textbf{sklearn} \\
\hline
Breast Cancer & F1 & $0.35 \pm 0.04$ s & $0.022 \pm 0.001$ s & $1.11 \pm 0.01$ s \\
Housing & Pearson & $39.0 \pm 0.1$ s & $3.06 \pm 0.30$ s & $2.25 \pm 0.59$ s \\
MiniBooNE & F1 & 446.5 s & $61.2 \pm 0.2$ s & 94.8 s \\
YearMSD & Pearson & 1346.3 s & $169.1 \pm 0.3$ s & 7.3 min \\
\end{tabular}
\caption{PFI with $r=5$ repeats}
\label{tab:ext-pfi}
\end{subtable}

\vspace{0.8em}

\begin{subtable}{\textwidth}
\centering
\begin{tabular}{l|r|r|r|r|r}
\textbf{Dataset} & \textbf{v1} & \textbf{v2} & \textbf{sklearn} & \textbf{W++} & \textbf{FastPD} \\
\hline
Breast Cancer & $0.20 \pm 0.01$ s & $0.009 \pm 0.001$ s & $0.89 \pm 0.16$ s & $\times$ & $\times$ \\
Housing & $38.9 \pm 0.1$ s & $2.41 \pm 0.24$ s & $83.2 \pm 2.0$ s & $4.01 \pm 0.52$ s & $3.50 \pm 0.61$ s \\
MiniBooNE & 444.9 s & $20.0 \pm 0.3$ s & 24.5 min & $\times$ & $\times$ \\
YearMSD & 1319.4 s & $47.5 \pm 0.4$ s & 1.2 hours & $28.6 \pm 0.8$ s & $115.4 \pm 2.6$ s \\
\end{tabular}
\caption{Full PDP}
\label{tab:ext-pdp}
\end{subtable}
\caption{Mean runtime $\pm$ standard deviation over five runs for the three tasks of \cref{tab:results}. Values without $\pm$ come from a single run and are copied from \cref{tab:results}. Values marked with * are estimated (\cref{sec:estimation_appendix}). W++ is \woodelfpp. W++ and FastPD support only regressors ($\times$ marks classifiers).}
\label{tab:results-extended}
\end{table*}

\section{Scaling Experiments}
\label{sec:scaling_appendix}

We study how the runtime of exact \epfi grows with the depth of the trees and with their number, for both versions of our algorithm.

\subsection{Tree Depth}
\label{sec:depth_appendix}

\begin{table*}[t]
\centering
\setlength{\tabcolsep}{6pt}
\renewcommand{\arraystretch}{1.15}
\begin{tabular}{l|c|r|r|r|r|r|r}
 & & \multicolumn{6}{c}{\textbf{Tree depth}} \\
\textbf{Dataset} & \textbf{Version} & \textbf{6} & \textbf{9} & \textbf{12} & \textbf{15} & \textbf{20} & \textbf{30} \\
\hline
Housing & v1 & 2.92 & 11.52 & 34.05 & 63.36 & 96.88 & 114.46 \\
        & v2 & 0.10 & 0.29 & 0.71 & 0.70 & 0.91 & 0.97 \\
\hline
MiniBooNE & v1 & 28.95 & 155.27 & 512.75 & 911.85 & n/a & n/a \\
          & v2 & 1.16 & 3.35 & 6.09 & 14.02 & n/a & n/a \\
\end{tabular}
\caption{Exact \epfi runtime in seconds as a function of LightGBM tree depth, for v1 (the sweep of \cref{alg:sweep}) and v2 (its row-wise variant, \cref{sec:v2}). Models are trained with no leaf budget, so the node count $K$ grows freely with depth and the trees become large. On MiniBooNE, depths 20 and 30 are omitted for both versions (n/a), as v1's cost is prohibitive. California Housing runs the full grid. v2 scales gently with depth because it processes only each row's prediction path ($O(nTD^2)$ in the best case) rather than every node ($O(nTKD)$).}
\label{tab:depth}
\end{table*}

\begin{table*}[t!]
\centering
\setlength{\tabcolsep}{6pt}
\renewcommand{\arraystretch}{1.15}
\begin{tabular}{l|r|r|r|r|r|r|r}
 & \multicolumn{6}{c}{\textbf{Tree depth}} \\
\textbf{Dataset} & \textbf{6} & \textbf{9} & \textbf{12} & \textbf{15} & \textbf{20} & \textbf{30} \\\hline
Housing   & 61 & 332 & 1033 & 1883 & 2842 & 3277 \\
MiniBooNE & 63 & 442 & 1854 & 4232 & 7307 & 10612 \\
\end{tabular}
\caption{Average number of leaves per tree in the LightGBM models of \cref{tab:depth},
as a function of tree depth. Trees are trained with no effective leaf budget (\texttt{num\_leaves} $= 2^{\text{depth}} - 1$) and only \texttt{min\_child\_samples}$=5$ as a growth constraint. Thus, each tree grows as complex as the depth and data allow: at depth~3, the tree is full ($2^3 - 1 = 7$ leaves), while at larger depths the number of leaves saturates well below $2^{\text{depth}}$. The larger MiniBooNE ($130$k rows) sustains far
more leaves than California Housing ($20.6$k rows), which plateaus around $3.3$k. Both
use $10$ trees.}
\label{tab:leaves}
\end{table*}

The two versions differ in how much of each tree they touch, and that difference is exactly what tree depth exposes. v1 (the sweep of \cref{alg:sweep}) re-predicts every node that splits on a feature, so its cost scales with the total node count $K$ at $O(nTKD)$. v2 (the row-wise variant of \cref{sec:v2}) instead follows only each row's prediction path, touching $O(TD)$ nodes per row for a best-case $O(nTD^2)$. Repeated features along a path can increase this cost up to $O(nTKD)$, but in practice v2 typically lies between these extremes and processes fewer nodes than v1. As trees deepen, $K$ grows much faster than $D$, so we expect the two to pull apart.

To stress this, we train LightGBM with 10 trees and \emph{without} a leaf budget, so the number of leaves, and hence $K$, grows freely with depth and the trees become large (see~\cref{tab:leaves}). We time exact \epfi for both versions on Housing (regression) and MiniBooNE (classification). On Housing we sweep the full range, depths 6 through 30. On MiniBooNE we stop at depth 15 and omit depths 20 and 30, where v1's per-node cost becomes prohibitive.

\Cref{tab:depth} confirms this trend. As tree depth increases, the performance gap between the two engines widens: v2 is substantially less sensitive to depth than v1. On MiniBooNE, v1 already requires about 900 seconds at depth 15, while v2 finishes in 14 seconds, and deeper trees become infeasible for v1. Thus, v2’s advantage grows with depth, increasing from roughly one order of magnitude to two orders of magnitude.

\subsection{Number of Trees}
\label{sec:trees_appendix}

\begin{table*}[t]
\centering
\setlength{\tabcolsep}{6pt}
\renewcommand{\arraystretch}{1.15}
\begin{tabular}{l|l|r|r|r|r|r}
 & & \multicolumn{5}{c}{\textbf{Number of trees}} \\
\textbf{Dataset} & & \textbf{10} & \textbf{50} & \textbf{100} & \textbf{500} & \textbf{1000} \\
\hline
Housing & v1 & 21.5 s & 73.5 s & 130.2 s & 11.6 min & 24.2 min \\
        & v2 & 0.60 s & 2.9 s & 5.4 s & 37.8 s & 86.2 s \\
        & leaves/tree & 332 & 220 & 202 & 192 & 191 \\
\hline
MiniBooNE & v1 & 5.2 min & 18.6 min & 31.4 min & 2 hours & 2.6 hours \\
          & v2 & 4.6 s & 24.8 s & 48.6 s & 272.9 s & 7.4 min \\
          & leaves/tree & 442 & 380 & 374 & 254 & 145 \\
\end{tabular}
\caption{Exact \epfi runtime as a function of the number of LightGBM trees at depth 9, for v1 and v2. The leaves/tree rows give the average number of leaves per tree, which falls as boosting adds trees. The models are trained as in \cref{tab:depth}.}
\label{tab:trees}
\end{table*}

Both versions are linear in the number of trees $T$: v1 runs in $O(nTKD)$, and v2 in $O(nTD^2)$ in the best case and $O(nTKD)$ in the worst case. To test this in practice, we fix the depth at 9 and train LightGBM ensembles with 10, 50, 100, 500, and 1000 trees, using the settings of \cref{tab:depth} (no leaf budget, \texttt{min\_child\_samples}$=5$). As before, we time exact \epfi for both versions on Housing and MiniBooNE.

\Cref{tab:trees} shows that the runtime grows roughly in proportion to the number of trees, and that v2 is more than an order of magnitude faster than v1 at every ensemble size. Going from 10 to 1000 trees multiplies the runtime of v2 by 97 on MiniBooNE and by 144 on Housing, and that of v1 by 30 on MiniBooNE and by 68 on Housing. Two effects explain the deviations from a factor of 100. First, later boosting rounds fit smaller trees (the leaves/tree rows). This slows the growth of v1, whose cost follows the number of nodes $K$, more than that of v2, whose cost follows the length of the prediction paths in the average case. Second, v2 visits every tree for each row, and larger models fit less well in the CPU cache. This likely explains why the time per tree of v2 on Housing rises from about 55 to 86 milliseconds beyond 100 trees. As a result, the gap between the two versions narrows as trees are added, from $36\times$ to $17\times$ on Housing and from $68\times$ to $21\times$ on MiniBooNE.

\end{document}